%% file: main.tex
\pdfoutput=1
\documentclass[runningheads]{llncs}
\pdftrailerid{}
\usepackage[T1]{fontenc}
\usepackage{lmodern}
\usepackage{graphicx}
\usepackage{amsmath,amssymb}
\usepackage{booktabs}
\usepackage[table]{xcolor}
\usepackage{algorithm}
\usepackage[noend]{algpseudocode}
\usepackage{microtype}
\usepackage{cite}
\usepackage[hidelinks]{hyperref}

\makeatletter\@secpenalty=0\makeatother
\newcommand{\Ut}{\widetilde U}
\newcommand{\R}{\mathbb{R}}
\newcommand{\ind}{\mathbf{1}}

\begin{document}

\title{Preserving Decisions, Not Gradients: Boundary-Margin Functional Memory for Replay-Free Continual Medical Image Segmentation}
\titlerunning{Boundary-Margin Functional Memory for Continual Segmentation}
\author{Md Shihabul Islam Shovo\inst{1} \and Nishi Kanta Paul\inst{1} \and Ciro Russo\inst{2} \and Claudio Marrocco\inst{2}}
\authorrunning{M.\,S.\,I. Shovo et al.}
\institute{NIMISHES Lab, Bangladesh\\
\email{shihabul900@gmail.com}, \email{nishikantapaul108@gmail.com}
\and
University of Cassino and Southern Lazio, Cassino, Italy\\
\email{\{ciro.russo,c.marrocco\}@unicas.it}}

\maketitle

\input{sections/1_abstract}
\input{sections/2_introduction}
\input{sections/3_related_work}
\input{sections/4_methodology}
\input{sections/5_experiments}
\input{sections/6_results}
\input{sections/7_conclusion}

\bibliographystyle{splncs04}
\bibliography{references}

\end{document}

%% file: sections/1_abstract.tex
\begin{abstract}
Segmentation models updated across hospitals or scanner vendors must learn each new labeled domain after earlier training images are no longer accessible. Replay-free continual learning preserves parameter importance, gradient subspaces or outputs, but none of these bounds how many previous segmentation decisions an update can change. We preserve the decision itself, at anatomical boundaries where small logit changes move a contour. For a frozen feature extractor with an affine head, BOUND-CL keeps a Frequent Directions sketch of pairwise margin-normalized sensitivities from ground-truth boundary bands, which bounds the fraction of stored reference predictions that an update can change. We show that such a bound must be invariant to transformations that change no prediction, namely positive rescaling and common shifts of the class logits, and derive a closed-form invariant certificate that keeps adaptation a convex second-order cone program, remains feasible at every stage and excludes degenerate heads. On two vendor orders of M\&Ms cardiac MRI, BOUND-CL lowers the previous-vendor boundary negative-flip rate from 4.2\% to 3.3\% relative to a matched boundary Jacobian memory at equal new-vendor Dice, using 76\,KB; the reverse order is not statistically resolved. Over six prostate MRI sites in three orders, it reduces average forgetting from 8.5 Dice points under fine-tuning to 2.6, against 3.9 for the boundary Jacobian, while replay of stored patients remains stronger. Realized disagreement followed the requested allowance, and held-out violations of the certificate were rare and small.

\keywords{Continual learning \and Medical image segmentation \and Functional memory \and Matrix sketching \and Invariance}
\end{abstract}

%% file: sections/2_introduction.tex
\section{Introduction}
\label{sec:intro}

A segmentation model that serves several hospitals rarely sees all of their data at once. New scanner vendors and protocols arrive over time, and data governance often prevents earlier training images from being retained. In domain-incremental continual learning~\cite{vandeven2022three} the label set stays fixed while the input distribution changes, and unconstrained fine-tuning on the newest domain causes catastrophic forgetting~\cite{kirkpatrick2017ewc}, also observed for medical segmentation across scanners and protocols~\cite{karani2018lifelong,ozgun2020importance,gonzalez2023lifelong}.

Replay-free methods preserve a proxy of past behaviour: important parameters~\cite{kirkpatrick2017ewc,aljundi2018mas}, outputs on current inputs~\cite{li2018lwf}, gradient or feature subspaces~\cite{farajtabar2020ogd,saha2021gpm,cheng2025coso}, or compressed functional sensitivity~\cite{heckel2022sketched}. None of them bounds what a clinician would want to know after an update: how many previous segmentation decisions have changed. A direction with large historical gradient energy may leave every label intact, whereas a low-energy direction can move the myocardial contour on which surface distances and volumes depend. We therefore ask:

\begin{quote}
\emph{Can a learner keep a compact, image-free summary that bounds the fraction of its past boundary decisions on a stored reference sample that an update can change, and use that bound to constrain adaptation over many domains?}
\end{quote}

\begin{figure}[t]
\centering
\includegraphics[width=\textwidth]{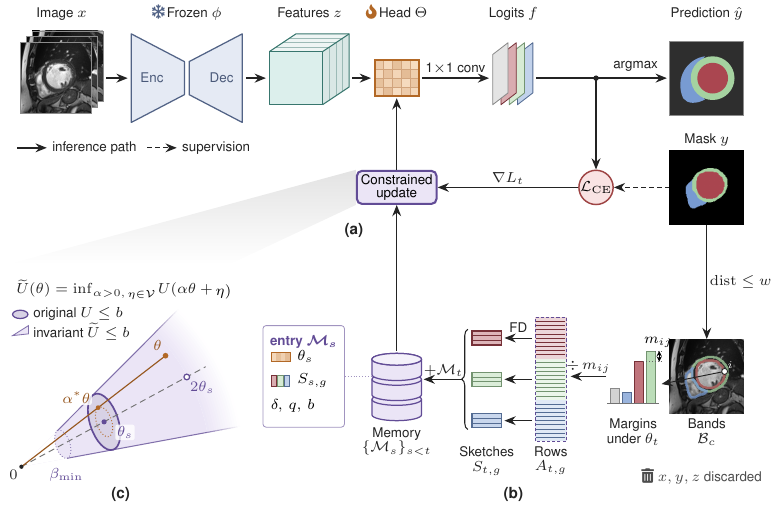}
\caption{Overview of BOUND-CL. (a) Only the affine head $\Theta$ on frozen features is trained, subject to budgets from the memory. (b) After domain $t$, margin-normalized sensitivity rows from boundary bands are sketched; only $\theta_t$, the sketches and $(\delta,q,b)$ are kept. (c) In centred coordinates, the invariant budget turns the ellipse $U\le b$ into a cone truncated at $\beta_{\min}$.}
\label{fig:overview}
\end{figure}

We answer this question for a frozen dense feature extractor with a trainable affine head, where every pairwise logit margin changes linearly in the head parameters. BOUND-CL (Fig.~\ref{fig:overview}) normalizes each margin's sensitivity by the margin itself, restricts it to boundary bands of the ground-truth masks, compresses it with Frequent Directions~\cite{ghashami2016fd}, and turns the result into a budget on how many reference predictions may change, certified on this sample and only approximate on unseen patients. Such a bound must respect the transformations that leave every decision unchanged: we show that a direct bound charges a rescaled head, or a common shift of all class logits, as complete disagreement. Our contributions are:
\begin{enumerate}
\item A boundary-conditioned memory of pairwise margin-normalized sensitivities with a certified bound on the fraction of changed reference predictions, never looser than normalizing by the smallest margin and valid under streaming compression (Sect.~\ref{sec:memory}).
\item A closed-form certificate invariant to every positive rescaling and common affine logit shift, with second-order cone constraints that keep every stage feasible, exclude degenerate heads and give an explicit radius of remaining plasticity (Sect.~\ref{sec:invariant}--\ref{sec:adapt}).
\item An evaluation centred on the certificate (invariance, tightness, held-out transfer, controllability) on two M\&Ms vendor orders~\cite{campello2021mms} with external ACDC data~\cite{bernard2018acdc} and on six prostate MRI sites in three orders~\cite{liu2020saml}, at matched adaptation and against controls that test whether simpler memories suffice.
\end{enumerate}

%% file: sections/3_related_work.tex
\section{Related Work}
\label{sec:related}

\paragraph{Continual medical image segmentation.}
Early work adapted networks across MRI scanners with domain-specific normalization~\cite{karani2018lifelong} or importance-based regularization~\cite{ozgun2020importance}. Rehearsal with dynamic memories~\cite{perkonigg2021dynamic} remains strong when images may be stored, and Lifelong nnU-Net~\cite{gonzalez2023lifelong} standardizes comparisons. Generative replay~\cite{chen2023garda}, source-free continual adaptation~\cite{li2025clms}, federated hypernetworks~\cite{qi2025feddah} and anatomical memories for adaptation~\cite{wang2025remind} address related settings. Our memory stores sensitivity summaries rather than images, features or a generative model.

\paragraph{What replay-free methods preserve.}
Regularization protects parameters ranked by Fisher information or output sensitivity~\cite{kirkpatrick2017ewc,aljundi2018mas}, distillation preserves outputs or local features on current inputs~\cite{li2018lwf,douillard2021plop}, and projection methods restrict updates to directions orthogonal to stored gradients or feature bases~\cite{farajtabar2020ogd,saha2021gpm} or to streamed low-rank subspaces~\cite{cheng2025coso}. Function-space approaches regularize predictions on memorable examples near the decision boundary~\cite{pan2020fromp} or sketch Jacobians to obtain guarantees for linearized models~\cite{heckel2022sketched}; the last is closest to ours. BOUND-CL differs in what it sketches (margin-normalized pairwise sensitivities grouped by anatomical boundary), in what it bounds (changes of discrete reference predictions, invariantly to prediction-preserving transformations) and in how the bound is used (cumulative budgets rather than excluded directions). Since loss of plasticity is a distinct failure mode~\cite{prakash2026spectral}, we compare methods at matched adaptation and report active constraints. Boundary-aware losses are established in segmentation~\cite{kervadec2021boundary}; we add none, and boundaries enter only through the historical constraints. Negative and positive flips of regression-free updates~\cite{yan2021pct} separate harmful from beneficial changes.

%% file: sections/4_methodology.tex
\section{Method}
\label{sec:method}

\subsection{Setting and Prediction-Preserving Transformations}
\label{sec:setting}

Labeled domains $\mathcal D_1,\dots,\mathcal D_T$ arrive in sequence over a fixed label set $\mathcal C=\{0,\dots,C-1\}$. At stage $t$ the learner can access only the training split of $\mathcal D_t$, its current model and a memory $\{\mathcal M_s\}_{s<t}$; earlier images, masks and features are unavailable, and the domain identity is not used at inference. A dense feature extractor $\phi$ is trained on $\mathcal D_1$ and frozen, giving features $z(x,u)\in\R^d$ at each position $u$. With $\tilde z=[z^\top,1]^\top$, the head is a $1\times1$ convolution $f(x,u;\theta)=\Theta\,\tilde z(x,u)$, $\Theta=[W\ \gamma]\in\R^{C\times(d+1)}$, with parameters $\theta=\mathrm{vec}_{\mathrm{row}}(\Theta)\in\R^{p}$, $p=C(d+1)$. For $\alpha>0$ and $v\in\R^{d+1}$, the head $\alpha\Theta+\ind v^{\top}$ multiplies every pairwise logit difference by $\alpha$ and leaves every predicted label unchanged (deterministic tie rule). In vectorized form these heads form the orbit
\begin{equation}
\mathcal O(\theta)=\{\alpha\theta+\eta:\ \alpha>0,\ \eta\in\mathcal V\},\qquad \mathcal V=\{\ind_C\otimes v:\ v\in\R^{d+1}\},
\label{eq:orbit}
\end{equation}
and $P=(I_C-\tfrac1C\ind\ind^{\top})\otimes I_{d+1}$ projects onto $\mathcal V^{\perp}$, the centred heads. A measure of how much an update changes past decisions should be constant on orbits.

\subsection{Boundary-Margin Functional Memory}
\label{sec:memory}

\paragraph{Anatomical groups.} After the head $\theta_s$ is accepted, BOUND-CL derives a band $\mathcal B_c(y)=\{u:\mathrm{dist}(u,\partial\{u':y(u')=c\})\le w\}$ (in mm) for each structure $c$ from the training masks. Each band defines a group $g\in\mathcal G_s$ (LV, MYO and RV, or the prostate gland) of reference points $i=(x,u)$ with patient-balanced weights $\omega_i\ge0$, $\sum_{i\in\mathcal I_{s,g}}\omega_i=1$, independent of the model's confidence.

\paragraph{Margin sensitivity.} Let $c_i=\arg\max_c f_c(x,u;\theta_s)$ be the reference prediction, $m_{ij}=f_{c_i}-f_j\ge0$ the pairwise margins at $\theta_s$ and $m_i=\min_{j\ne c_i}m_{ij}$. For a displacement $\Delta_s=\theta-\theta_s$, linearity gives the exact identity
\begin{equation}
m_{ij}(\theta)=m_{ij}+a_{ij}^{\top}\Delta_s,\qquad a_{ij}=(e_{c_i}-e_j)\otimes\tilde z_i ,
\label{eq:margin}
\end{equation}
with class basis vectors $e_c$. A point is \emph{stable} if $m_i\ge\epsilon$ for a margin floor $\epsilon>0$. The group summary normalizes each competitor by its own margin,
\begin{equation}
H_{s,g}=\sum_{i\in\mathcal I_{s,g}:\,m_i\ge\epsilon}\omega_i\sum_{j\ne c_i}\frac{a_{ij}a_{ij}^{\top}}{m_{ij}^{2}},\qquad
q_{s,g}=\sum_{i\in\mathcal I_{s,g}}\omega_i\,\ind[m_i<\epsilon],
\label{eq:H}
\end{equation}
so that consuming the margin to competitor $j$ costs one unit, whatever the logit scale. A Jacobian summary omits the division and cannot distinguish a large harmless logit change from a small change at a nearly tied pixel; dividing by the smallest margin $m_i$ charges distant competitors as if they were the runner-up.

\paragraph{Disagreement bound.} Let $F_{s,g}(\theta)=\sum_i\omega_i\ind[\hat y_i(\theta)\ne c_i]$ be the weighted fraction of changed reference predictions, and $\mathrm{NF}_{s,g}$, $\mathrm{PF}_{s,g}$ the weighted negative and positive flips with respect to the ground truth~\cite{yan2021pct}. Subscripts are dropped when unambiguous.

\begin{proposition}
\label{prop:bound}
Let $S$ and $\delta\ge0$ satisfy $0\preceq H-S^{\top}S\preceq\delta P$. Then
\begin{equation}
\mathrm{NF}(\theta)+\mathrm{PF}(\theta)\le F(\theta)\le U(\theta):=q+\|S \Delta_s\|_2^2+\delta\|P \Delta_s\|_2^2 .
\label{eq:U}
\end{equation}
Without sketching ($S^{\top}S=H$, $\delta=0$), $U$ never exceeds the bound obtained with $m_i$ in place of $m_{ij}$ in~\eqref{eq:H}.
\end{proposition}
\begin{proof}
If the prediction at a stable point changes, some $j\ne c_i$ satisfies $m_{ij}+a_{ij}^{\top}\Delta_s\le0$ by~\eqref{eq:margin}, so $(a_{ij}^{\top}\Delta_s)^2/m_{ij}^{2}\ge1$ and the point contributes at least its weight to $\Delta_s^{\top}H\Delta_s$. Unstable points contribute at most their weight, collected in $q$. Hence $F\le q+\Delta_s^{\top}H\Delta_s\le U$. The second claim follows from $m_{ij}\ge m_i$, and every flip is a changed prediction.
\end{proof}

\paragraph{Streaming compression.} Writing $H=A^{\top}A$ with rows $\sqrt{\omega_i}\,a_{ij}^{\top}/m_{ij}$ of stable points, BOUND-CL streams the rows through Frequent Directions (FD)~\cite{ghashami2016fd} with capacity $r$, never materializing $A$ or $H$. Each compression subtracts the $r$-th squared singular value $\zeta$ of the buffer from all squared singular values, and the accumulated shrinkage $\delta=\sum\zeta$ gives $0\preceq H-S^{\top}S\preceq\delta I$~\cite{ghashami2016fd}. Since $\ind^{\top}(e_{c_i}-e_j)=0$, all rows lie in $\mathcal V^{\perp}$, and FD keeps only directions spanned by its inputs; hence $X=H-S^{\top}S$ satisfies $X=PXP$ and $\xi^{\top}X\xi\le\delta\|P\xi\|_2^2$ for every $\xi\in\R^{p}$, the condition of Proposition~\ref{prop:bound}. We set $S\gets SP$ to remove round-off. The entry $\mathcal M_s=\{\theta_s,(S_{s,g},\delta_{s,g},q_{s,g},b_{s,g})_{g}\}$ occupies $p\,(1+\sum_g r)$ values; images, masks, features and logits are discarded. Restricting~\eqref{eq:H} to correctly predicted points ($c_i=y_i$) with unchanged weights bounds $\mathrm{NF}$ alone by the same argument. All guarantees concern the weighted reference sample, not unseen patients.

\subsection{Invariant Certificate}
\label{sec:invariant}

We store the centred reference head, $\theta_s\gets P\theta_s$, which changes no prediction, and write $K=S^{\top}S+\delta P$.

\begin{proposition}
\label{prop:inv}
(i) For every $\lambda>0$ and $\eta\in\mathcal V$, $F(\lambda\theta_s+\eta)=0$, whereas $U(\lambda\theta_s+\eta)\ge q+(\lambda-1)^2(C-1)(1-q)$; with $\delta\|\Delta_s\|_2^2$ in place of $\delta\|P\Delta_s\|_2^2$ the bound grows by a further $\delta\|\eta\|_2^2$.
(ii) The certificate $\Ut(\theta):=\inf\{U(\theta'):\theta'\in\mathcal O(\theta)\}$ satisfies $F\le\Ut\le U$, is constant on orbits and equals $q$ at $\theta_s$. If $\theta^{\top}K\theta>0$, then with $(\cdot)_+=\max(\cdot,0)$
\begin{equation}
\Ut(\theta)=q+\theta_s^{\top}K\theta_s-\frac{(\theta^{\top}K\theta_s)_+^2}{\theta^{\top}K\theta},\qquad
\alpha^{\ast}=\frac{\theta^{\top}K\theta_s}{\theta^{\top}K\theta}.
\label{eq:closed}
\end{equation}
\end{proposition}
\begin{proof}
(i) Orbits preserve predictions. Since $SP=S$ and $P\eta=0$, $U(\lambda\theta_s+\eta)=q+(\lambda-1)^2\theta_s^{\top}K\theta_s$, and $\theta_s^{\top}K\theta_s\ge\theta_s^{\top}H\theta_s=(C-1)(1-q)$ because $a_{ij}^{\top}\theta_s=m_{ij}$. As $\theta_s\perp\mathcal V$, $\|(\lambda-1)\theta_s+\eta\|_2^2=(\lambda-1)^2\|\theta_s\|_2^2+\|\eta\|_2^2$.
(ii) Every $\theta'\in\mathcal O(\theta)$ has the predictions of $\theta$, so $F(\theta)=F(\theta')\le U(\theta')$. $U$ is constant along $\mathcal V$, and $\alpha\mapsto q+(\alpha\theta-\theta_s)^{\top}K(\alpha\theta-\theta_s)$ is a convex quadratic whose infimum over $\alpha>0$ is~\eqref{eq:closed}, approached as $\alpha\to0^{+}$ if $\theta^{\top}K\theta_s\le0$. As $K\eta=0$, \eqref{eq:closed} is unchanged by $\theta\mapsto\lambda\theta+\eta$; $\alpha=1$ gives $\Ut\le U$, and $\theta=\theta_s$ gives $q$.
\end{proof}

A doubled head thus receives a bound of at least one although no prediction changes. Cross-entropy gradients have class rows summing to zero and never move the $\mathcal V$ component, but adaptive optimizers, weight decay and other losses do, so an audit of arbitrary heads must ignore it. Geometrically, $\Ut-q$ is the squared $K$-distance from $\theta_s$ to the ray $\{\alpha\theta\}$ in centred coordinates (Fig.~\ref{fig:overview}c); evaluating it needs $S\theta$ and the stored $S\theta_s$, i.e., $O(rp)$ operations per group.

\subsection{Risk-Constrained Adaptation}
\label{sec:adapt}

Each stored group gets a budget $b_{s,g}=q_{s,g}+\tau$ with common allowance $\tau$. Setting $\beta=1/\alpha$ in $U(\alpha\theta)\le b$ and scaling by $\beta^2$ gives the second-order cone constraint
\begin{equation}
\left\|\begin{bmatrix}S_{s,g}(\theta-\beta_{s,g}\theta_s)\\ \sqrt{\delta_{s,g}}\,(P\theta-\beta_{s,g}\theta_s)\end{bmatrix}\right\|_2\le\sqrt{b_{s,g}-q_{s,g}}\;\beta_{s,g},\qquad \beta_{s,g}\ge\beta_{\min},
\label{eq:socp}
\end{equation}
jointly convex in $(\theta,\beta_{s,g})$. The limit $\beta_{\min}$ restricts the scale search to $\alpha\le1/\beta_{\min}$, so~\eqref{eq:socp} enforces $\widehat U(\theta)=\min_{0<\alpha\le1/\beta_{\min}}U(\alpha\theta)\ge\Ut(\theta)$, which remains valid and translation invariant, equals $\Ut$ whenever $\alpha^{\ast}\le1/\beta_{\min}$, and does not increase when the head is enlarged. Adaptation on domain $t$ solves
\begin{equation}
\min_{\theta,\{\beta_{s,g}\}}\ L_t(\theta)\quad\text{s.t. \eqref{eq:socp} for all } s<t,\ g\in\mathcal G_s,
\label{eq:problem}
\end{equation}
where $L_t$, the pixel-wise cross-entropy on the current training split, is convex in $\theta$. We use projected gradient descent, whose projection is a small second-order cone program, accept a head only if $\widehat U_{s,g}\le b_{s,g}$ for every group, then centre it and add its memory entry (Fig.~\ref{fig:overview}b).

\begin{proposition}
\label{prop:feas}
Let $b_{s,g}=q_{s,g}+\tau$ with $0<\tau<1-q_{s,g}$, $\beta_{\min}\le1$, and let $\mathcal F_t$ be the heads feasible for~\eqref{eq:problem}. (i) $\mathcal F_t$ is convex and contains $\theta_{t-1}$, so every stage is feasible. (ii) $\mathcal F_t$ contains no head with $P\theta=0$, i.e., no head that ties all classes everywhere. (iii) Let $\kappa_{s,g}=\widehat U_{s,g}(\theta_{t-1})$ be attained at $\alpha_{s,g}$, and $\|\xi\|_{K}^2=\xi^{\top}K_{s,g}\xi$. Then $\theta_{t-1}+\xi\in\mathcal F_t$ whenever $\alpha_{s,g}\|\xi\|_{K}\le\sqrt{b_{s,g}-q_{s,g}}-\sqrt{\kappa_{s,g}-q_{s,g}}$ for all $s<t$ and $g$; for the newest memory the radius is $\sqrt\tau$.
\end{proposition}
\begin{proof}
(i) $\mathcal F_t$ projects an intersection of convex sets~\eqref{eq:socp}. $\theta_{t-1}$ satisfies the constraints of stages $s<t-1$ because it was accepted and centring leaves $\widehat U$ unchanged, and its own with $\beta=1$, since $U_{t-1,g}(\theta_{t-1})=q_{t-1,g}$. (ii) If $P\theta=0$, then $K\theta=0$ and $U(\alpha\theta)=q+\theta_s^{\top}K\theta_s\ge q+(C-1)(1-q)\ge1>b$ for all $\alpha$. (iii) By the triangle inequality, $\|\alpha(\theta_{t-1}+\xi)-\theta_s\|_{K}\le\sqrt{\kappa-q}+\alpha\|\xi\|_{K}\le\sqrt{b-q}$; the minimum defining $\kappa$ is attained because $U(\alpha\theta_{t-1})\to q+\theta_s^{\top}K\theta_s>b$ as $\alpha\to0^{+}$. For $s=t-1$, $\kappa=q$ and $\alpha=1$.
\end{proof}

Feasibility therefore never fails, and plasticity is lost only through constraints whose slack $b-\kappa$ is consumed; an active constraint ($\kappa=b$) admits only updates that do not increase it to first order, so we report the fraction of active constraints. $\beta_{\min}$ keeps the lifted cone~\eqref{eq:socp} away from its apex $(\theta,\beta)=(0,0)$, through which the degenerate heads of (ii) would enter the closure of $\mathcal F_t$.

%% file: sections/5_experiments.tex
\section{Experimental Setup}
\label{sec:exp}

\paragraph{Data.} \emph{Cardiac MRI:} the M\&Ms training release~\cite{campello2021mms} contains 75 annotated studies from each of vendors A and B, which we split at the patient level into 45 training, 10 validation and 20 test patients (end-diastolic and end-systolic frames; labels background, LV, MYO, RV), evaluating both orders A$\rightarrow$B and B$\rightarrow$A. ACDC~\cite{bernard2018acdc} (150 patients, labels mapped to M\&Ms) is an external cohort never used for normalization, selection or tuning. Slices are resampled in-plane to 1.25\,mm, normalized per volume between the 1st and 99.5th intensity percentiles and cropped to $160\times160$. \emph{Prostate MRI:} the six-site dataset of Liu et al.~\cite{liu2020saml} contains T2-weighted volumes from NCI-ISBI 2013~\cite{bloch2015nci} (sites A, B; 30 each), I2CVB~\cite{lemaitre2015i2cvb} (C; 19) and PROMISE12~\cite{litjens2014promise12} (D--F; 13, 12, 12), acquired at 1.5 or 3\,T with and without endorectal coils; zonal labels of A and B are merged into whole-gland masks (two classes, one group). We prespecify three orders, A$\rightarrow\cdots\rightarrow$F, its reverse, and C$\rightarrow$E$\rightarrow$A$\rightarrow$F$\rightarrow$B$\rightarrow$D, with three-fold patient-level cross-validation within each site and a fifth of each training fold for validation. Slices are resampled in-plane to 0.5\,mm, normalized as above and cropped to $256\times256$.

\paragraph{Implementation.} $\phi$ is a 2D U-Net~\cite{ronneberger2015unet} with $d=64$ output channels, trained with the head on the first domain of each order and fold and then frozen, so all head-only methods share its features ($p=260$ for cardiac, $p=130$ for prostate MRI). We use $w=2$\,mm, patient-balanced weights, $\epsilon=0.05$, $r=24$ per group and $\beta_{\min}=0.5$, so a memory entry occupies 75.9\,KB (three groups) or 13.0\,KB (one group). Adaptation runs 300 projected gradient steps with backtracking on cached features; projections use CVXPY~\cite{diamond2016cvxpy}. All runs use five seeds.

\paragraph{Baselines.} Head-only methods on the same features are sequential fine-tuning, the stage-1 head, EWC~\cite{kirkpatrick2017ewc}, LwF~\cite{li2018lwf}, GPM~\cite{saha2021gpm} on augmented head inputs, a head-compatible CoSO~\cite{cheng2025coso} and a sketched Jacobian~\cite{heckel2022sketched} over uniform pixels. Three controls test whether simpler memories suffice: a \emph{boundary Jacobian} with rows $\sqrt{\omega_i}\,a_{ij}$ (no margin normalization; same bands, sketches and invariant constraint); a \emph{diagonal} memory $\mathrm{diag}(H_{s,g})$ with the same constraint (not certified); and a centred \emph{angular} penalty $\mu\sum_s(1-\cos\angle(P\theta,\theta_s))$, invariant to the same orbits but blind to data. Joint training and replay (five cardiac patients; two per earlier prostate site) store images and serve as privileged references; full-network fine-tuning measures the adaptation forgone by freezing $\phi$.

\paragraph{Operating points.} As strengths and budgets are not comparable across methods, each method is swept over a predefined grid (six allowances $\tau$ from 0.02 to 0.8 for BOUND-CL) and evaluated where its new-domain validation Dice is closest to one point below that of sequential fine-tuning (validation targets 84.0\% for A$\rightarrow$B and 85.0\% for B$\rightarrow$A, whereas Table~\ref{tab:main} reports test Dice; per new site, order and fold for prostate MRI). Targets 0.5 and 2 points below are prespecified sensitivity analyses, and selection never uses earlier domains.

\paragraph{Metrics and statistics.} Primary endpoints on test patients of earlier domains are the boundary negative-flip rate (NFR), i.e., the patient-balanced fraction of band pixels ($w=2$\,mm from test masks, fixed for all methods) that the head accepted when the domain was learned labels correctly and the current head incorrectly~\cite{yan2021pct}, and the normalized surface Dice (NSD) at 2\,mm~\cite{nikolov2021nsd} of the myocardium or gland. Secondary endpoints are Dice, positive-flip rate (PFR), LV volumes, ejection fraction (EF), myocardial volume and HD95; for six sites, final mean Dice (ACC), backward transfer (BWT)~\cite{lopezpaz2017gem}, average forgetting~\cite{chaudhry2018rwalk}, worst-site Dice, plasticity (Dice on each new site when learned) and active constraints. Certificates are assessed on the reference sample (validity, slack $\Ut-F$) and on held-out patients. Patients are the statistical unit: intervals bootstrap patients and seeds (10{,}000 resamples) with Holm adjustment over eight primary contrasts (against the boundary Jacobian and the non-invariant bound $U$; two endpoints; two orders); correlations over candidate heads are bootstrapped over trajectories.

%% file: sections/6_results.tex
\section{Results}
\label{sec:results}

\begin{figure}[t]
\centering
\includegraphics[width=\textwidth]{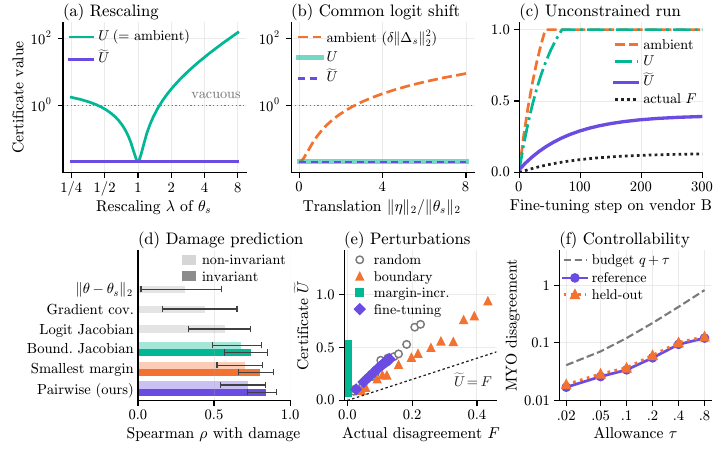}
\caption{Certificate analysis on the vendor-A MYO memory. (a,~b) Prediction-preserving rescaling and translation of $\theta_s$ ($F=0$). (c) Unconstrained Adam fine-tuning on vendor B (values clipped at 1). (d) Rank correlation with measured damage, 60 candidate heads (95\% intervals). (e) Controlled perturbations. (f) Allowance against realized disagreement.}
\label{fig:certificate}
\end{figure}

\paragraph{Invariance and certificate quality.} Figure~\ref{fig:certificate}a,b verifies Proposition~\ref{prop:inv} on the vendor-A MYO memory ($q=0.021$): rescaling the reference head changes no prediction, yet $U$ reaches 1.75 at $\lambda=0.25$ and 3.10 at $\lambda=2$, and the ambient variant charges a logit shift of norm $8\|\theta_s\|_2$ with 8.98, whereas $\Ut$ stays at $q$. Along unconstrained Adam fine-tuning (Fig.~\ref{fig:certificate}c) the ambient bound becomes vacuous ($>1$) after 43 steps and $U$ after 70, although only 13\% of the reference predictions change within 300 steps; $\Ut$ stays informative (0.39) while $\alpha^{\ast}$ (not plotted) falls to 0.81. Under controlled perturbations (Fig.~\ref{fig:certificate}e) the median ratio $\Ut/F$ is 2.1 for boundary-sensitive, 3.2 for random and 3.1 for fine-tuning directions, whereas margin-increasing updates change almost no prediction but are charged up to 0.53, as the quadratic is symmetric. Over all accepted heads (30 cardiac and 675 prostate head--group pairs), $F\le\widehat U$ held on the reference sample in every case and no certificate was vacuous (median slack 0.071 and 0.064; sketch term a median 18\% and 21\% of $\Ut-q$). On held-out patients, disagreement exceeded the certificate for 2 of 30 cardiac pairs (RV, by ${\le}\,0.011$) and 31 of 675 prostate pairs (4.6\%; mean excess 0.006, max.\ 0.024), mostly at sites with ${\le}\,9$ training patients: the certificate transfers approximately but is no population guarantee.

\paragraph{Does the memory predict damage?} Over 60 candidate heads from 12 trajectories (Fig.~\ref{fig:certificate}d), parameter distance and gradient covariance weakly predict band disagreement on previous-vendor test patients ($\rho=0.31$ and 0.44), and restricting a logit Jacobian to boundary bands raises $\rho$ from 0.57 to 0.68. With invariance, pairwise normalization reaches $\rho=0.84$, against 0.80 with the smallest margin (overlapping intervals) and 0.74 for the boundary Jacobian (B$\rightarrow$A: 0.79 vs.\ 0.73). Invariance helps the normalized estimator more (0.72 to 0.84) than the control (0.68 to 0.74), whose rescaling charge scales with small squared band margins.

\paragraph{Controllability.} As $\tau$ grows from 0.02 to 0.8 (Fig.~\ref{fig:certificate}f), the realized MYO disagreement on the reference sample rises monotonically from 0.017 to 0.121 below the budget, held-out disagreement tracks it within 0.008, new-vendor Dice rises from 81.6\% to 85.1\% and active constraints fall from 100\% to 33\%. The allowance thus orders the stability--plasticity trade-off, though inactive constraints leave disagreement far below large budgets. At the matched allowance $\tau=0.1$ the MYO budget $b=q+\tau=0.121$ is conservative but not vacuous ($F=0.034$).

\input{tables/tab_main}

\paragraph{Retention at matched adaptation.}\looseness=-1 Sequential fine-tuning raises new-vendor Dice from 79.6\% to 85.1\% on A$\rightarrow$B but lowers previous-vendor Dice from 87.9\% to 84.2\%, flips 9.6\% of band pixels and reduces myocardial NSD from 82.4\% to 74.8\% (Table~\ref{tab:main}). Among matched replay-free methods, BOUND-CL has the lowest NFR in both orders (3.3\% and 3.2\%) and the highest NSD (81.1\% and 79.9\%). The angular and diagonal controls reach 4.9\% and 4.5\% on A$\rightarrow$B, so neither scale invariance nor per-parameter sensitivity alone explains the gain. GPM and CoSO reach lower NFR but stop at 82.6\% and 83.1\% Dice, where the BOUND-CL allowance sweep gives 2.1\% at 83.0\%. Replay gives 3.0\% with 12.8\,MB of images, and full-network fine-tuning reaches 87.3\% new-vendor Dice, 2.2 points above the head, at 11.8\% NFR. On A$\rightarrow$B, BOUND-CL lowers NFR by 0.9 points [0.3, 1.6] and raises NSD by 0.9 [0.1, 1.8] relative to the boundary Jacobian, and by 1.1 [0.4, 1.8] and 1.1 [0.3, 2.0] relative to the non-invariant bound (Holm-adjusted 95\% CIs). On B$\rightarrow$A all four differences keep their sign but include zero; the median $\alpha^{\ast}$ of fine-tuned heads is 0.93 there against 0.82, so less scale drift is removed. The net band-error change (NFR$-$PFR) is $+1.6$ points for BOUND-CL versus $+2.3$, $+2.8$ and $+5.5$ for the boundary Jacobian, the non-invariant bound and fine-tuning, so fewer corrections do not explain the reduction.

\input{tables/tab_prostate}

\begin{figure}[t]
\centering
\includegraphics[width=\textwidth]{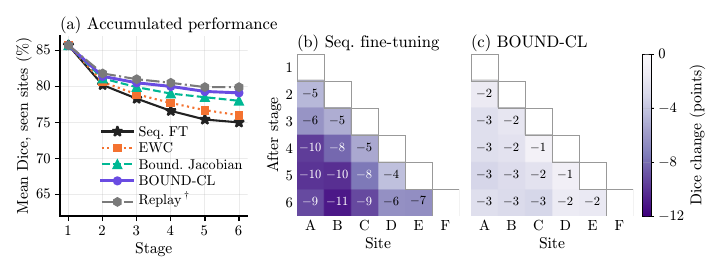}
\caption{Six-site prostate MRI. (a) Mean Dice over the sites seen so far (three orders). (b,~c) Change of each site's Dice since the stage at which it was learned, order A$\rightarrow\cdots\rightarrow$F.}
\label{fig:prostate}
\end{figure}

\paragraph{Six-site continual learning.} Over five forgetting transitions (Table~\ref{tab:prostate}, Fig.~\ref{fig:prostate}), sequential fine-tuning forgets 8.5 Dice points on average and leaves a worst-site Dice of 68.1\%. BOUND-CL forgets 2.6 points (2.4, 2.8 and 2.6 in the three orders), against 3.9 for the boundary Jacobian and 4.4 for the diagonal memory, raises the worst-site Dice to 74.1\% and lowers the historical NFR from 10.8\% to 4.0\%, by 1.3 points [0.6, 2.1] relative to the boundary Jacobian, with 65.0\,KB after five entries. Its plasticity is 1.1 points below fine-tuning, and active constraints fall from 60\% at stage 2 to 29\% at stage 6, so accumulating memories did not progressively freeze the head. GPM and CoSO miss the target Dice widely, replay forgets less (2.1 points), and full-network fine-tuning adapts best (85.8\%, 4.4 points above the head) but forgets 12.5 points.

\input{tables/tab_ablation}

\paragraph{Which ingredients matter?} On A$\rightarrow$B (Table~\ref{tab:ablation}), pairwise normalization gives a lower NFR than the smallest margin (3.3\% versus 3.6\%) or none (4.2\%). Low-margin, high-gradient and uniform reference points at the same count give 3.8\%, 3.9\% and 4.0\%, so boundaries are not merely a proxy for uncertain pixels, whereas bands of predicted masks give 3.4\%, so annotated contours are not essential; widths of 1--3\,mm perform alike. A pooled sketch raises the RV-band NFR from 4.1\% to 5.8\%. The diagonal memory gives 4.5\%, the exact covariance 3.2\% with over ten times the memory, and $r=8$ inflates $\delta$ until the target Dice is unreachable. Without the sketch term ($\delta=0$) the reference-sample bound failed for 7 of 60 candidates (RV). A scalar penalty reaches a similar mean (3.5\%) but a larger seed standard deviation (0.9 versus 0.4 points), and hard projection limits new-vendor Dice to 82.4\%. Conditioning the memory on correct predictions raises PFR from 1.7\% to 2.4\% but also NFR to 3.6\%, so we keep the original memory.

\paragraph{Anatomical measurements, scaling and external data.} After A$\rightarrow$B, sequential fine-tuning increases the previous-vendor EF error from 3.9 to 5.8 points, the LV end-diastolic volume error from 9.8 to 14.9\,mL and the myocardial HD95 from 5.2 to 7.9\,mm, against 4.2 points, 10.7\,mL and 5.6\,mm for BOUND-CL (agreement with reference masks, not a clinical validation). A dense covariance grows quadratically with the feature dimension, to 50.5\,MB per domain at $d=512$, the sketch linearly, to 599.2\,KB, while their NFR gap widens from 0.0 to 0.6 points. On ACDC after A$\rightarrow$B, BOUND-CL reaches 84.1\% Dice against 81.9\% for fine-tuning and 83.7\% for the boundary Jacobian (stage-1 head 84.6\%). After B$\rightarrow$A, fine-tuning reaches 84.9\%, above BOUND-CL (84.3\%); ACDC was acquired on Siemens scanners~\cite{bernard2018acdc}, the manufacturer of M\&Ms vendor A~\cite{campello2021mms}, so retention and external generalization are distinct objectives. Constrained adaptation took 2.3\,min against 0.6\,min for fine-tuning.

%% file: tables/tab_main.tex
\begin{table}[t]
\centering
\caption{Cardiac MRI at matched new-vendor Dice (five seeds). $D_{\mathrm{new}}$/$D_{\mathrm{old}}$: Dice on the new/previous vendor; NFR: boundary negative-flip rate; NSD: myocardial surface Dice (2\,mm). Bold: best matched head-only method.}
\label{tab:main}
\setlength{\tabcolsep}{2.6pt}
\footnotesize
\begin{tabular}{@{}l r cccc c cccc@{}}
\toprule
 & Mem. & \multicolumn{4}{c}{Vendor A $\rightarrow$ B} & & \multicolumn{4}{c}{Vendor B $\rightarrow$ A}\\
\cmidrule(lr){3-6}\cmidrule(lr){8-11}
Method & (KB) & $D_{\mathrm{new}}$ & $D_{\mathrm{old}}$ & NFR & NSD & & $D_{\mathrm{new}}$ & $D_{\mathrm{old}}$ & NFR & NSD\\
\midrule
Joint training$^{\dagger}$ & -- & 86.4 & 87.6 & 3.1 & 81.9 &  & 87.5 & 86.5 & 2.8 & 80.6\\
Stage-1 head & 0 & 79.6 & 87.9 & 0.0 & 82.4 &  & 81.2 & 86.8 & 0.0 & 81.3\\
Seq.\ fine-tuning & 0 & 85.1 & 84.2 & 9.6 & 74.8 &  & 86.0 & 83.7 & 8.1 & 74.9\\
\midrule
EWC~\cite{kirkpatrick2017ewc} & 2.1 & 84.0 & 85.6 & 6.4 & 77.9 &  & 85.0 & 85.0 & 5.8 & 77.6\\
LwF~\cite{li2018lwf} & 1.0 & 84.1 & 86.0 & 5.9 & 78.6 &  & 85.2 & 85.3 & 5.2 & 78.1\\
GPM~\cite{saha2021gpm} & 10.4 & 82.6$^{\ddagger}$ & 87.1 & 2.9 & 81.0 &  & 84.1$^{\ddagger}$ & 86.1 & 2.7 & 80.2\\
CoSO~\cite{cheng2025coso} & 10.4 & 83.1$^{\ddagger}$ & 86.8 & 3.6 & 80.4 &  & 84.4$^{\ddagger}$ & 85.9 & 3.1 & 79.6\\
Sketched Jac.~\cite{heckel2022sketched} & 75.9 & 84.0 & 86.3 & 5.1 & 79.3 &  & 85.0 & 85.6 & 4.6 & 78.7\\
\midrule
Angular, ctrl. & 1.0 & 84.0 & 86.4 & 4.9 & 79.6 &  & 85.0 & 85.7 & 4.3 & 78.8\\
Diagonal, ctrl. & 4.2 & 84.0 & 86.6 & 4.5 & 79.9 &  & 85.1 & 85.8 & 3.9 & 79.2\\
Bound.\ Jacobian, ctrl. & 75.9 & 83.9 & 86.9 & 4.2 & 80.2 &  & 85.1 & 86.0 & 3.7 & 79.4\\
\rowcolor{black!6}BOUND-CL & 75.9 & 84.1 & \textbf{87.2} & \textbf{3.3} & \textbf{81.1} &  & 85.1 & \textbf{86.2} & \textbf{3.2} & \textbf{79.9}\\
\midrule
Replay$^{\dagger}$ & 12.8\,MB & 84.2 & 87.3 & 3.0 & 81.4 &  & 85.2 & 86.1 & 3.4 & 79.6\\
Full-network FT$^{\S}$ & 0 & 87.3 & 82.9 & 11.8 & 72.6 &  & 88.0 & 82.6 & 10.2 & 72.9\\
\bottomrule
\end{tabular}
\\[2pt]\parbox{\linewidth}{\scriptsize $^{\dagger}$Stores past images. $^{\ddagger}$Target $D_{\mathrm{new}}$ not reachable; closest grid point. $^{\S}$Also updates $\phi$. Ctrl.: control with the same constraint form (Sect.~\ref{sec:exp}).}
\end{table}

%% file: tables/tab_prostate.tex
\begin{table}[t]
\centering
\caption{Six-site prostate MRI (three orders, three folds, five seeds). ACC: final mean Dice; Forg.: average forgetting (here equal to $-$BWT); Worst: worst-site Dice; NFR, NSD: historical boundary flips and gland surface Dice; Plast.: new-site Dice; Act.: active constraints (\%). Symbols as in Table~\ref{tab:main}.}
\label{tab:prostate}
\setlength{\tabcolsep}{2.8pt}
\footnotesize
\begin{tabular}{@{}l r cccccc c@{}}
\toprule
Method & Mem.\ (KB) & ACC & Forg. & Worst & NFR & NSD & Plast. & Act.\\
\midrule
Seq.\ fine-tuning & 0 & 75.0 & 8.5 & 68.1 & 10.8 & 71.6 & 81.4 & --\\
EWC~\cite{kirkpatrick2017ewc} & 5.2 & 76.0 & 6.1 & 70.4 & 7.9 & 74.7 & 80.1 & --\\
LwF~\cite{li2018lwf} & 0.5 & 76.1 & 6.3 & 69.9 & 8.3 & 74.8 & 80.5 & --\\
GPM~\cite{saha2021gpm} & 16.9 & 75.7 & 3.2 & 70.7 & 4.5 & 78.7 & 76.9$^{\ddagger}$ & --\\
CoSO~\cite{cheng2025coso} & 16.9 & 75.8 & 3.7 & 69.6 & 5.2 & 78.0 & 77.5$^{\ddagger}$ & --\\
Sketched Jac.~\cite{heckel2022sketched} & 65.0 & 77.1 & 4.8 & 72.0 & 6.4 & 76.1 & 80.2 & --\\
\midrule
Angular, ctrl. & 2.6 & 76.9 & 5.3 & 71.6 & 7.0 & 75.9 & 80.4 & --\\
Diagonal, ctrl. & 5.2 & 77.6 & 4.4 & 72.1 & 5.9 & 76.7 & 80.4 & --\\
Bound.\ Jacobian, ctrl. & 65.0 & 78.0 & 3.9 & 72.8 & 5.3 & 77.6 & 80.4 & 44\\
\rowcolor{black!6}BOUND-CL & 65.0 & \textbf{79.1} & \textbf{2.6} & \textbf{74.1} & \textbf{4.0} & \textbf{78.9} & 80.3 & 40\\
\midrule
Replay$^{\dagger}$ & 81.9\,MB & 79.9 & 2.1 & 75.5 & 3.6 & 80.0 & 80.8 & --\\
Joint training$^{\dagger}$ & -- & 82.9 & -- & 80.2 & -- & 82.9 & -- & --\\
Full-network FT$^{\S}$ & 0 & 75.4 & 12.5 & 67.2 & 15.2 & 66.2 & 85.8 & --\\
\bottomrule
\end{tabular}
\end{table}

%% file: tables/tab_ablation.tex
\begin{table}[t]
\centering
\caption{Ablations on A$\rightarrow$B at the matched point (75.9\,KB unless stated; evaluation band fixed at 2\,mm). $^{\ddagger}$Target $D_{\mathrm{new}}$ not reachable. $^{\ast}$Not certified.}
\label{tab:ablation}
\setlength{\tabcolsep}{2.2pt}
\scriptsize
\begin{tabular}{@{}l cccc @{\hspace{9pt}} l cccc@{}}
\toprule
Variant & $D_{\mathrm{new}}$ & NFR & PFR & NSD & Variant & $D_{\mathrm{new}}$ & NFR & PFR & NSD\\
\midrule
\textbf{BOUND-CL} & 84.1 & 3.3 & 1.7 & 81.1 & Band width 1\,mm & 84.1 & 3.5 & 1.7 & 80.9\\
No margin normalization & 83.9 & 4.2 & 1.9 & 80.2 & Band width 3\,mm & 84.0 & 3.4 & 1.6 & 81.0\\
Smallest margin $m_i$ & 84.0 & 3.6 & 1.6 & 80.8 & Band width 5\,mm & 84.1 & 3.7 & 1.7 & 80.7\\
Non-invariant bound $U$ & 84.0 & 4.4 & 1.6 & 80.0 & Diagonal (4.2\,KB) & 84.0 & 4.5 & 1.8 & 79.9\\
Uniform points & 84.1 & 4.0 & 1.8 & 80.3 & Rank $r=8$ (26.0\,KB) & 83.2$^{\ddagger}$ & 2.9 & 1.3 & 81.4\\
Low-margin points & 84.0 & 3.8 & 1.6 & 80.5 & Exact cov.\ (812.2\,KB) & 84.2 & 3.2 & 1.7 & 81.2\\
High-gradient points & 84.0 & 3.9 & 1.7 & 80.4 & No sketch term$^{\ast}$ & 84.2 & 3.6 & 1.8 & 80.7\\
Bands of predicted masks & 84.1 & 3.4 & 1.7 & 81.0 & Scalar penalty & 84.0 & 3.5 & 1.7 & 80.9\\
Pooled sketch, no groups & 84.0 & 3.9 & 1.7 & 80.6 & Hard projection & 82.4$^{\ddagger}$ & 2.6 & 1.1 & 81.6\\
 &  &  &  &  & Correct points only & 84.2 & 3.6 & 2.4 & 80.9\\
\bottomrule
\end{tabular}
\end{table}

%% file: sections/7_conclusion.tex
\section{Discussion and Conclusion}
\label{sec:conclusion}

BOUND-CL preserves past segmentation decisions rather than a gradient or parameter proxy. Pairwise margin-normalized sensitivity in boundary bands yields a compact memory with a certified bound on changed reference predictions, and the infimum over prediction-preserving transformations removes failures that make it vacuous; the constraints are convex, stay feasible and show through their slack where plasticity is spent. The invariant certificate predicted boundary damage better than gradient, Jacobian, diagonal and angular summaries, its allowance controlled disagreement, and at matched adaptation it reduced boundary negative flips on cardiac MRI and forgetting over six prostate sites; the reverse cardiac order was unresolved, and replay remains stronger where patients may be stored.

The guarantee covers the affine head on frozen features and the weighted reference sample, not unseen patients, where violations concentrated at sites with few training patients. Freezing the extractor cost 2.0--2.2 points of new-vendor Dice on cardiac and 4.4 points of new-site Dice on prostate MRI, though full-network fine-tuning forgot most; the symmetric quadratic also charges margin-increasing updates, and one entry is added per domain. Nonlinear heads, memory merging and population-level guarantees remain open.